\documentclass[
]{ceurart}

\usepackage{listings}
\usepackage{subcaption}
\begin{document}

\copyrightyear{2026}
\copyrightclause{Copyright for this paper by its authors.
  Use permitted under Creative Commons License Attribution 4.0
  International (CC BY 4.0).}

\conference{International Workshop on Ontologies for Autonomous Robotics (ROBONTICS), TriCoLore, December 3rd 2026, PTH Brixen College, Bressanone, Italy}

\title{Grounded, Automated, and Explainable: A Neurosymbolic Framework for Robot Affordance Reasoning}


\author{Bastien Dussard}[%
orcid=0009-0001-8800-8853,
email=bastien.dussard@laas.fr
]
\cormark[1]
\address{LAAS-CNRS, Université de Toulouse, Toulouse, France}

\author{Guillaume Sarthou}[%
orcid=0000-0002-4438-2763,
email=guillaume.sarthou@laas.fr
]

\cortext[1]{Corresponding author.}

\begin{abstract}
  For autonomous robots to operate effectively in dynamic and social environments, they must possess an understanding of their physical capabilities and the objects they can interact with, to determine which action possibilities they afford (affordances). While ontologies provide an interpretable foundation for knowledge representation in robotics, existing approaches often struggle to combine low-level hardware descriptions with high-level multi-agent reasoning and human-understandable explainability. In this paper, we present a consolidated view of previous contributions that together form a neurosymbolic framework integrating hardware grounding, formal Description Logic reasoning, and explanation verbalization into an end-to-end affordance pipeline. First, raw robot hardware descriptions are automatically abstracted through an Large Language Model (LLM)-guided pipeline into a populated knowledge graph to capture embodiment morphology. Second, cascaded ontological rules and matching patterns infer single-agent functional affordances and multi-agent cooperative affordances. Third, to bridge formal logic with human operators, we leverage LLMs to translate raw Web Ontology Language (OWL) justification traces into fluent natural language explanations. By unifying hardware-grounded semantic models, single and multi-agent affordance reasoning, and natural language justification, our framework advances transparent, trustworthy knowledge-driven autonomy for collaborative robotics.
  
\end{abstract}


\maketitle

\section{Introduction}

In robotics, possessing explicit knowledge about which actions a robotic agent can engage in is critical for applications ranging from heterogeneous multi-robot fleet management to human-robot interaction.
However, determining which actions a robotic agent can perform depends on core factors that define its action space. First, the robot's embodiment, encompassing both its hardware and software, defines its general abilities, ranging from physical locomotion and manipulation to perception. Second, these abilities must be grounded in the environment, specifically in relation to the objects that populate it. Objects possess structural properties or contextual states that can be exploited by the robot's capabilities. For instance, a robot equipped with a parallel-jaw gripper and a motion planner possesses a grasping capability, which pairs with environmental objects that fit within the gripper or feature accessible handles. In other words, objects exhibit \textit{dispositions} while robots possess \textit{capabilities}, where their mutual compatibility gives rise to an action possibility. This concept, known as \textit{affordance}~\cite{gibson1979ecological}, underscores that an agent's actionable potential must be modeled through the interplay between its embodiment and the environment's properties.

Robotic affordance research has traditionally adopted an object-centric view, predicting contact points or functional object parts while assuming a fixed, compatible robot morphology~\cite{zech2017computational}. Recently, foundation models (Large Language Models and Vision-Language Models, or LLMs/VLMs) have enabled zero-shot affordance detection~\cite{brohan2023can, qian2024affordancellm}, yet they still overlook platform-specific hardware constraints and rely on decoupled control layers. To bridge perception and control, Vision-Language-Action models map multimodal inputs directly to motor commands. However, they suffer from poor cross-platform transfer when hardware changes~\cite{o2024open} and rely on implicit world models rather than explicit, verifiable representations.

Conversely, the Knowledge Representation community in cognitive and industrial robotics formalizes explicit abstractions (e.g., capabilities, dispositions, affordances) to provide action possibilities to downstream symbolic reasoning engines~\cite{olivares2019review}. Unlike foundation models, ontologies offer formal traceability, the foundation for explainability, and can be used as static knowledge bases or updated continuously to provide dynamic state tracking. However, conventional formal frameworks rely heavily on expert manual authoring of both domain ontologies and inference rules to maintain a task-consistent representation and prevent logical inconsistencies that could lead to erroneous inferences. 

To bridge these paradigms, neurosymbolic frameworks combine explicit world models with foundation models, leveraging LLMs/VLMs for commonsense interpretation, multimodal knowledge graph enrichment, and symbol grounding while retaining symbolic verifiability~\cite{pomarlan2026cogwheels, de2026bigger}. Coupling formal knowledge graph reasoning with subsymbolic models enables robotic systems to adapt to unseen scenarios while preserving decidability and explainability~\cite{herron2025potential}. For instance, recent efforts in cognitively inspired reasoning have sought to couple ontological representations with reactive robotics workflows, demonstrating how explicit semantic models can support dynamic, real-world execution~\cite{pomarlan2024hanging}. However, the generated knowledge graph must still be grounded in the robot's physical embodiment to derive its capabilities, which define the action possibilities tailored to its morphology and adapted to the entities within its environment.

Following this research direction, we adopt a neurosymbolic paradigm to dynamically instantiate, maintain, and query an explicit ontology-based model of a robot's affordances. To ground this representation in the robot's physical embodiment, our approach leverages a LLM to automatically abstracts the robot's Unified Robot Description Format (URDF) file into a semantic model. Rather than relying on a static, manually authored knowledge base, these affordances are derived through formal reasoning, drastically reducing the knowledge engineering burden. Furthermore, this architecture enhances system transparency and explainability by translating formal ontological justifications into human-readable explanations using LLM verbalization.

In this paper, we present a consolidated view of our neurosymbolic framework which builds upon previous contributions to integrate hardware grounding, formal ontological reasoning, and natural language explanation into a unified affordance pipeline. This work serves as a synthesis of three years of work on robot affordances across three core components:

\begin{itemize}
    \item \textbf{Embodiment Grounding (Section~\ref{sec:grounding}):} 
    We present an automated pipeline that leverages an LLM to lift and abstract robot hardware descriptions into a populated embodied knowledge graph, establishing a semantic representation of the robot's physical morphology~\cite{dussard2026extracting, dussard2026taxonomy}.
    
    \item \textbf{Affordance Reasoning (Section~\ref{sec:reasoning}):}  
    We define cascaded ontological rules and representation patterns that leverage the embodied knowledge graph and environmental entities to deterministically infer agent capabilities, object dispositions, single- and multi-agent relational affordances~\cite{dussard2023ontological, dussard2024functional, dussard2024agent}.
    
    \item \textbf{Inference Explainability (Section~\ref{sec:explainability}):}  
    We exploit the deterministic, tractable nature of these symbolic inference traces, utilizing a local LLM to translate formal justification into natural language explanations~\cite{dussard2025evaluating}.
\end{itemize}

While the individual components of this architecture have been presented in focused articles, this paper serves as a comprehensive synthesis of our neurosymbolic framework, detailing the complete operational pipeline. Unifying these contributions within a single manuscript allows us to analyze their inter-module dependencies and provide an in-depth discussion on the key open challenges that remain for fully autonomous deployment. To ensure a clear and consistent analysis, each contribution section follows a structured progression: a recall of the module's objective, a discussion of relevant literature, an outline of open challenges, and a discussion of what the specific module enables within the overall affordance framework.

\section{Embodiment Grounding: Building a Semantic Robot Abstraction}
\label{sec:grounding}

Since a robot's affordance relations with its environment depend inherently on its physical embodiment, constructing a semantic model of its constituent components is an essential first step toward deriving its general-purpose capabilities. For instance, a two-fingered parallel gripper indicates an underlying grasping capability, whereas a camera paired with a human-detection algorithm suggests the capacity to track nearby human operators.

While foundational standards and domain models provide rich taxonomies~\cite{fiorini2015extensions, gonccalves2015knowledge} defining robot components, instantiating a knowledge graph from a robot description format, such as the Unified Robot Description Format (URDF), typically relies on manual knowledge engineering. This introduces significant overhead whenever a new platform is acquired or existing hardware is modified.

To alleviate this burden, automated robot model construction can be conceptualized across three abstraction levels: (i) \textit{symbolic lifting}, which directly translates XML tags into instances; (ii) \textit{semantic grounding}, which types each individual according to its corresponding taxonomic class; and (iii) \textit{semantic abstraction}, which populates the graph exclusively with high-level functional entities rather than maintaining a 1-to-1 mapping with raw structural elements. Most existing approaches target only symbolic lifting (e.g., \texttt{Link(cam\_link)}, \texttt{PrismaticJoint(cam\_head\_joint)})~\cite{kunze2011towards, borcard2025towards}, still requiring manual intervention to align instances with the target schema (e.g., \texttt{Camera(cam\_link)}) and to encapsulate multi-part hardware into abstract components (e.g., grouping RGB and infrared optical frames under a single camera). Recently, neurosymbolic approaches have leveraged LLMs to automate semantic grounding, but focus primarily on external environmental scene graphs~\cite{shuai2026usd}. While effective for flat object topologies, these methods do not handle deeply nested kinematic trees and rely strongly on explicit entity identifiers.

To bridge this gap, we leverage the commonsense reasoning capabilities of LLMs to perform both \textit{semantic grounding} and \textit{semantic abstraction} over complex URDF morphologies, guided by a user-provided target schema. Because URDF link and joint names rarely follow standardized naming conventions (e.g., a camera link might be named \texttt{"cam\_rgb"}, \texttt{"camera\_link"}, or \texttt{"rgb\_frame"}), heuristic parsers fail to infer component roles reliably. Rather than feeding the entire raw URDF file into a monolithic prompt, our step-by-step pipeline enforces alignment with the target representation through taxonomy-constrained prompting, yielding a functional knowledge graph of typed, interconnected instances compatible with our downstream formal affordance reasoning module.

\subsection{Contribution Summary}

To automate the transition from low-level kinematic descriptors to high-level populated ontologies, our pipeline goes beyond simple \textit{symbolic lifting} to execute both \textit{semantic grounding} and \textit{semantic abstraction}, that is aggregating complex multi-link topologies into typed functional hardware components. To this end, we define a custom taxonomy comprising four top-level component categories (\texttt{Sensor}, \texttt{EndEffector}, \texttt{Locomotion}, and \texttt{BodyPart}) alongside their constituent functional parts. To accommodate heterogeneous robot morphologies, the taxonomy is populated with subsumption axioms covering a wide variety of hardware components and functional frames (e.g., $\texttt{RGBCamera} \sqsubseteq \texttt{Camera} \sqsubseteq \texttt{VisionSensor}$ and $\texttt{RGBOpticalFrame} \sqsubseteq \texttt{OpticalFrame} \sqsubseteq \texttt{SensorFrame}$).

Rather than relying on a single end-to-end prompt that embeds the entire URDF model alongside the complete taxonomy, our pipeline decomposes semantic abstraction into dedicated, task-specific sub-steps. Below, we outline the neurosymbolic guardrails used to mitigate LLM limitations, followed by a step-by-step overview of the pipeline's execution.

\paragraph{Neurosymbolic Integration}
To overcome the brittleness of rule-based naming heuristics, our pipeline leverages LLM commonsense reasoning to interpret URDF link names, and joint identifiers/types. Because passing large taxonomies to LLMs risks context overloading and hallucination, we enforce two neurosymbolic guardrails. First, for each ontology-informed step, the LLM is prompted with a single subsumption layer at a time, restricting the decision space while preserving the concept graph's structural hierarchy. The pipeline iterates down the hierarchy until it reaches a leaf concept or the selection stabilizes between passes. Second, to explore non-trivial reasoning paths and avoid overfitting to local naming patterns, each LLM call is sampled across multiple zero-shot passes at a higher temperature ($T = 0.7$). Each stochastic output undergoes deterministic syntactic validation, followed by a majority voting consensus mechanism to select the final output.

\paragraph{Pipeline Overview}
To process deeply nested kinematic hierarchies, our framework employs a bottom-up, iterative abstraction pipeline driven by nested loops and structural graph purging. An \textbf{Outer Loop} enforces a domain-informed execution order across component categories, progressing from terminal sensors, to peripheral end-effectors and locomotion systems, and finally to central structural body parts. For each category, an \textbf{Inner Loop} transforms isolated URDF sub-trees into formal semantic structures through three sequential phases, with some steps leveraging LLM interpretations:

\begin{enumerate}
    \item \textbf{Link Extraction:} Candidate terminal links for the active category are parsed and traced upward to their mounting parent links, isolating localized kinematic sub-chains.
    \item \textbf{Semantic Grounding:} The LLM classifies and aggregates the isolated sub-chains using taxonomy-guided prompting across two topological strategies: a \textit{bottom-up track} for tree-like assemblies (clustering leaf branches into composite components like multi-finger grippers) and a \textit{top-down track} for continuous kinematic chains (segmenting structural limbs like manipulator arms).
    \item \textbf{Ontological Population \& Validation:} Extracted components receive canonical identifiers, undergo topological integrity checks to prevent orphan nodes or broken chains, and are asserted into the OWL ABox with class memberships and part-hood relations.
\end{enumerate}

Once a component is abstracted, a graph-purging mechanism removes its links from the active URDF graph, systematically exposing new terminal components for subsequent iterations while maintaining strict context boundaries.

\begin{figure}
    \centering
    \includegraphics[width=\columnwidth]{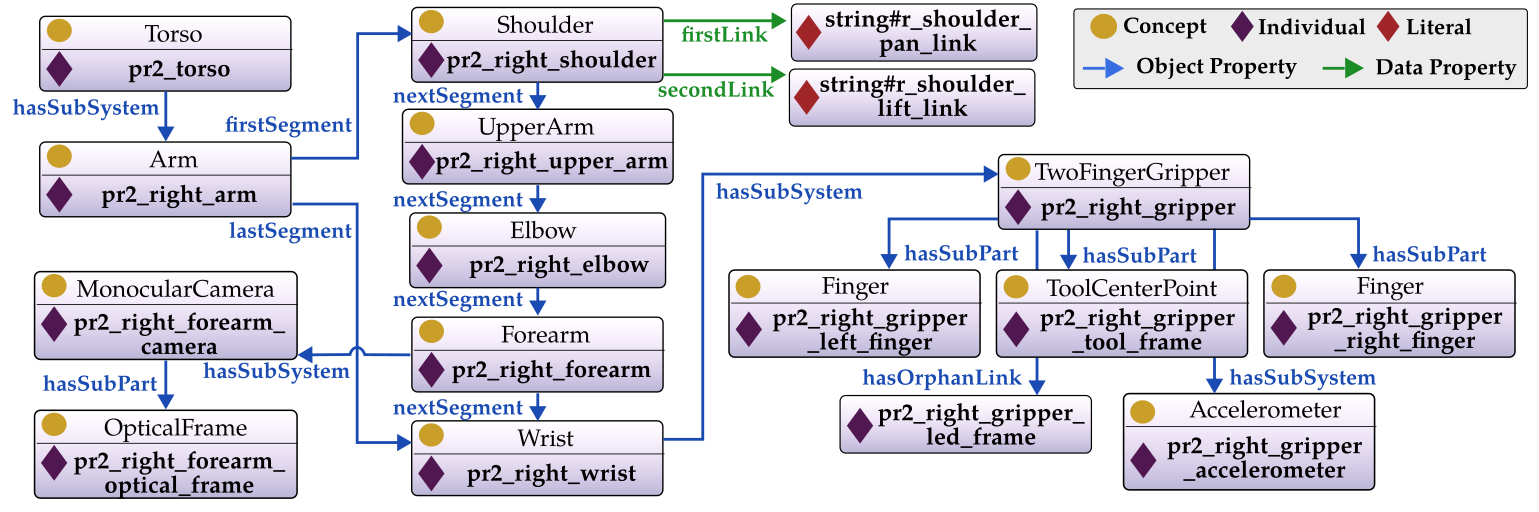}
    \caption{Comprehensive semantic abstraction of the PR2 right arm into a populated knowledge graph.}\label{fig:pr2_arm_ontology}
\end{figure}

\paragraph{PR2 Robot Arm Abstraction Example}
To illustrate the output of the grounding pipeline, Figure~\ref{fig:pr2_arm_ontology} presents the semantic abstraction of the PR2 robot's right arm, from the torso down to its gripper assembly. The pipeline instantiates and types tree-like macro-components (e.g., \texttt{TwoFingerGripper(pr2\_right\_gripper)}) and their subparts (e.g., \texttt{Finger(pr2\_right\_gripper\_left\_finger)}), while preserving structural part-hood relation between instances (i.e., \texttt{hasSubPart}). It also handles chain-like  macro-components (e.g., \texttt{Arm(pr2\_right\_arm)}) and their lower-level segments (e.g., \texttt{Shoulder(pr2\_right\_shoulder)}), while accounting for their sequential nature (i.e., \texttt{firstSegment, nextSegment, lastSegment}). To maintain consistent topology between the URDF tree and the generated abstraction, all macro-level components are connected through subsystem relations (i.e., \texttt{hasSubSystem}), thus retaining the structure of the original robot morphology with for instance, where the wrist has the gripper as a subsystem.

For unclassified low-level links, structural continuity is preserved using a dedicated \texttt{hasOrphanLink} property (e.g., \texttt{pr2\_right\_gripper\_led\_frame}), facilitating manual inspection or future classification. Merging multiple physical links into composite instances during semantic abstraction does not compromise internal kinematic topology. Instead, the population phase asserts ordered data property assertions (e.g., \texttt{firstLink}, \texttt{secondLink}) that preserve the exact sequential chain of URDF link frames encapsulated within each abstract individual.

For ease of exploration and integration with downstream affordance reasoning modules, our pipeline also introduces a central robot instance (\texttt{pr2\_robot}). It anchors all macro-level components through dedicated relations (e.g., \texttt{pr2\_robot}, \texttt{hasSensor}, \texttt{pr2\_right\_forearm\_camera}), but has been omitted from Figure~\ref{fig:pr2_arm_ontology} for better visual clarity.

\subsection{Open Challenges}

Overall, this pipeline establishes semantic grounding by providing the robot with self-awareness of its morphological constitution, serving as the entry point for downstream capability and affordance reasoning rules that ground actions within physical embodiment. Nevertheless, to further enrich the semantic abstractions leveraged by our ontology-based framework, we identify four key open research directions: 

\paragraph{I. Closed-Loop LLM-Ontology Validation}
While taxonomy-constrained prompting restricts outputs to valid schema concepts, our current grounding pipeline operates primarily in an open-loop fashion, passing the generated knowledge graph directly to downstream reasoning modules. However, subtle semantic misclassifications can propagate and corrupt subsequent affordance inference. A key architectural challenge lies in establishing a closed-loop neurosymbolic feedback mechanism, where logical inconsistencies detected by the DL reasoner are fed back to the LLM to iteratively verify and self-correct the embodiment abstraction.

\paragraph{II. Online Embodiment Adaptation}
Currently, semantic robot abstraction is performed offline as a static initialization step prior to deployment. In dynamic environments, however, a robot's functional embodiment evolves over time due to tool use (e.g., grasping a blade temporarily grants a cutting capability), hardware faults (e.g., actuator or sensor degradation), or modular reconfiguration. Supporting online, incremental re-grounding (where runtime perceptual and proprioceptive events dynamically update the robot's semantic abstraction) remains an open challenge essential for ensuring that downstream affordance reasoning continuously adapts to newly emerging or lost action possibilities.

\paragraph{III. Software Component Abstraction}
While our embodiment grounding phase successfully models physical morphology, it does not yet capture the robot's software stack. Incorporating software is essential, as hardware requires active modules to enable functional operations (e.g., pairing a camera with an object detection algorithm yields high-level perception capabilities). 

Although prior work formalizes ROS computational entities (nodes, topics, action servers) for interface discovery~\cite{tiddi2017ontology} and runtime adaptation~\cite{rezende2025rosa}, these frameworks rely on extensive manual knowledge engineering, limiting scalability. To maintain automation, future iterations of our framework will extend the grounding phase to the computational stack. By conducting a runtime meta-analysis of active on-board ROS components and using LLMs to map them against a software taxonomy, the system can automatically instantiate a unified knowledge graph encompassing both physical hardware and running software modules.

\paragraph{IV. Environment Abstraction}
While our pipeline targets robot URDF files, this neurosymbolic framework naturally generalizes to environmental scene representations like Universal Scene Description (USD) graphs. Unlike embedding-based pipelines that rely on subsymbolic Retrieval-Augmented Generation (RAG), which could be at the expense of explainability if the embedding does not hold semantic information, our approach maintains an explicit, human-interpretable knowledge graph. 

Recent work explores symbolically translating USD formats into ontologies~\cite{nguyen2024translating}, and LLMs enable zero-shot USD grounding~\cite{shuai2026usd}. However, existing methods perform a direct $1\!:\!1$ mapping of raw scene objects (e.g., asserting every single cereal piece individually), introducing massive reasoning overhead. In contrast, our bottom-up aggregation mechanism could prune non-essential primitives and merge over-segmented entities into unified symbolic instances, ensuring the knowledge graph remains concise and optimized for downstream affordance reasoning.\\

\noindent Overall, our automated embodiment grounding acts as a translation layer that connects seamlessly with the downstream reasoning engine. With this URDF-to-ontology semantic grounding, our framework eliminates the need to rewrite the abstraction from scratch when deploying the reasoning engine on a new robot morphology. Specifically, by leveraging a user-provided taxonomy, the grounding pipeline translates raw URDF models into a standardized, semantically rich knowledge graph that connects natively with the capability, disposition, and affordance rules (Section~\ref{sec:reasoning}). This enables reasoning over abstract concepts (e.g., \texttt{EndEffector}) rather than platform-specific link and joint identifiers (e.g., \texttt{r\_gripper\_l\_finger\_joint}), thus decoupling the reasoning engine from the underlying hardware. Consequently, if a robot's hardware changes or the taxonomy evolves, the system only requires re-running the grounding pipeline on the updated model to reflect those changes in the semantic abstraction. It avoids manual updates and enables dynamic reconfigurability, which is particularly valuable in heterogeneous multi-robot fleets and modular robotics.

\section{Affordance Reasoning: Deriving Robot Action Possibilities}
~\label{sec:reasoning}

While grounding physical embodiment models a robot's hardware components (Section~\ref{sec:grounding}), deriving affordances requires additional abstractions that relate this composition to the actualizable aspects of its environment. For instance, a robot with a parallel-jaw gripper lacks grasping affordances in an environment without graspable objects. Consequently, the semantic knowledge graph must embed environmental abstractions alongside embodiment. Moreover, it should use an intermediate layer of abstractions through \textit{capabilities} (agent-side) and \textit{dispositions} (object-side) to bridge functional components with action-oriented concepts. Decoupling component mapping via these semantic primitives introduces representational precision and architectural flexibility, as diverse hardware or objects can share identical capabilities or dispositions. Overall, these abstractions enable inferring affordances across multiple levels, ranging from individual agent-object \textit{functional affordances} to multi-agent \textit{cooperative affordances}. Users (or other symbolic modules) can subsequently query this knowledge representation to directly answer questions such as \textit{``Which affordances do you have within this situation?''}.

Ontologies can be viewed as formal conceptualizations that define a taxonomy of concepts and properties, forming a static schema (or vocabulary). While this static layer can serve as a knowledge base queried by external symbolic modules (e.g., Prolog), ontologies also support instantiation, that is describing specific situations through interconnected individuals grounded in the taxonomy to form a knowledge graph.
While manually authoring the taxonomy is reasonable, as domain experts best understand the abstractions required for a given task, manually populating the instantiation is burdensome, requiring the creation and linkage of numerous class membership and relation assertions. Fortunately, grounding ontologies in Description Logic (DL) enables automated reasoning through logical axioms and inference rules, allowing the system to automatically derive explicit assertions from implicit knowledge.

Such a dynamic and automated knowledge graph is our aim with this semantic affordance reasoning framework, deriving representations of the various aspects of the robot's affordance relations directly on instantiated data. For instance, we aim to infer that the PR2 robot has a grasping affordance toward a mug, or that it has a collaborative cutting affordance toward a tomato with a TIAGo robot. Building upon prior literature in ontology-based affordance modeling, we propose reasoning patterns across the various levels of abstraction required to infer robot affordances from an embodied perspective. By combining DL reasoning with custom rule-based inference, we demonstrate that our approach yields a rich knowledge graph depicting both individual robot action possibilities and cooperative multi-agent behaviors.

In the remainder of this section, we first review prior literature on capability and affordance modeling within robotics ontologies, before presenting our proposed ontological framework, remaining open challenges, and system-level integration.

\subsection{Related Work}

While various ontological frameworks have contributed to formalizing capabilities and affordances, they largely fall short of dynamically populating and updating a knowledge graph with instance-level action possibilities grounded in physical embodiment.

\paragraph{Capability Modeling and Inference}
Various capability and skill taxonomies have been proposed within the robotics ontology community, primarily originating from industrial manufacturing domains~\cite{stenmark2015knowledge, jarvenpaa2021capability}. While these taxonomies effectively model platform-specific operational requirements (e.g., bolting or welding tasks), they rarely capture the generic, high-level capabilities required by cognitive robots operating in unstructured environments (e.g., detecting and tracking human operators). To bridge components with functional skills, prior approaches have introduced inference patterns linking a robot's hardware composition to its enabled capabilities~\cite{perzylo2019capability, weser2020ontology}. However, these models predominantly rely on class-level General Concept Inclusions (GCIs), property chains, or predefined platform templates. Consequently, while they support querying high-level capabilities associated with abstract component classes, they fail to address the specific challenge of inferring instance-based capabilities directly from a robot's dynamically parsed physical embodiment.

In contrast, our proposed ontology reasoning patterns derive robot capabilities directly from their instantiated embodiment abstractions using standard DL reasoning, while symmetrically modeling their environmental counterparts through object dispositions.

\paragraph{Affordance Modeling in Robotics Ontologies}
Affordance formalizations in robotics have evolved from object-centric abstractions to interaction-based models. Early semantic approaches~\cite{lemaignan2010oro} modeled affordances as intrinsic, agent-independent object properties (e.g., \texttt{canBeManipulated}), while subsequent extensions~\cite{gonccalves2015knowledge} added generic, ungrounded capability assertions (e.g., \texttt{canGrab}). To link object states with task execution, Bessler et al.~\cite{bessler2020formal} formalized object dispositions and object-to-object interactions (e.g., container-tool), though still omitting the robot's hardware stack. In assistive and industrial domains, affordances have been operationalized via rule-based reasoning to match agent abilities with patient needs~\cite{umbrico2020modeling} or task assignability~\cite{umbrico2020ontology}. Conversely, foundational ontological frameworks~\cite{toyoshima2022affordances} prioritize ontological purity over operational utility, making them difficult to deploy on runtime, instance-based knowledge graphs.

Our framework bridges these gaps by matching capability-disposition pairs through automated reasoning patterns grounded in physical embodiment. It further models object-to-object and agent-to-agent compatibility relations, ensuring that action possibilities only emerge when agents possess the requisite capabilities.

\subsection{Contribution Summary}

Robot affordance modeling requires formalizing the foundational elements that enable action possibilities to emerge: agent-side \textit{capabilities} and object-side \textit{dispositions}. Then, by evaluating the compatibility between these complementary properties, affordance relations can be derived dynamically, not only between a single agent and an object (\textit{functional affordance}), but also across multi-agent systems executing cooperative tasks (\textit{cooperative affordance}). 

\paragraph{Capability/Disposition Modeling and Reasoning}
Building upon the morphological grounding phase presented in Section~\ref{sec:grounding}, the populated knowledge graph serves as the foundation for inferring an agent's operational capabilities. A robot possesses a specific capability if it incorporates a requisite set of functional components. For example, a grasping capability is enabled when the agent embeds both a physical gripper and a motion planning module. Composite capabilities can likewise emerge from a conjunction of lower-level capabilities, for instance a fetching capability arising from the combination of grasping and navigating capabilities.

\begin{figure}[h]
    \centering
    \includegraphics[width=\columnwidth]{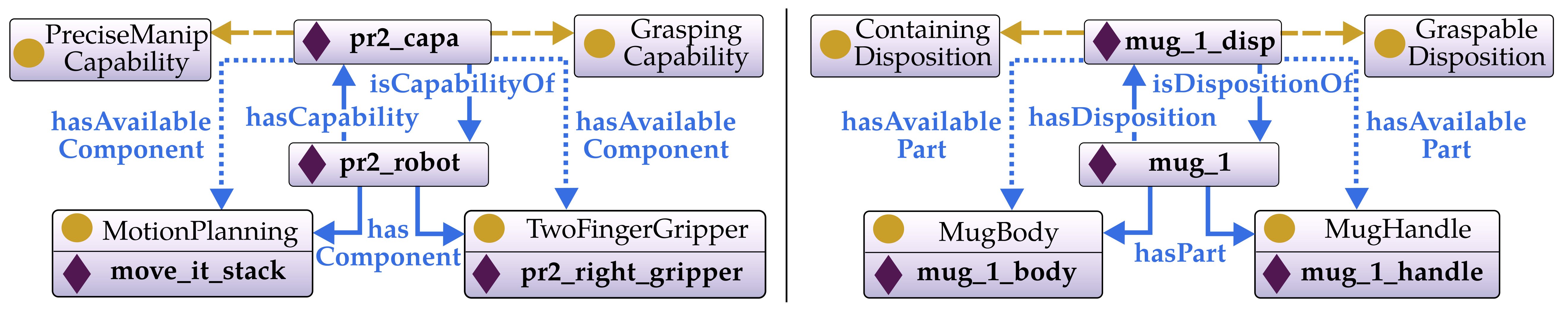}
    \caption{Ontology reasoning patterns to infer agent capabilities (left) and object dispositions (right) from their constituent components and parts. Dashed arrows denote inheritance. Dotted arrows denote property chains.}
    \label{fig:capa_disp_ontology}
\end{figure}

To support an instance-based approach without inflating the knowledge graph, we introduce a single capability entity per agent (e.g., \texttt{pr2\_capa}). All inferred capability types are asserted dynamically as class memberships over this central individual. Each capability concept is formalized through an equivalence axiom specifying the exact conjunction of components or sub-capabilities required for its emergence (e.g., \texttt{GraspingCapability $\equiv$ hasComponent some Gripper}). Using a property chain, all functional components belonging to the root robot instance (i.e., \texttt{pr2\_robot}) are linked directly to its capability entity. Standard DL reasoners then evaluate which equivalent class expressions are satisfied, dynamically classifying the capability individual under the appropriate capability concepts, as shown in Figure~\ref{fig:capa_disp_ontology} (left) with the inferred \texttt{GraspingCapability(pr2\_capa)} assertion.

Given the complementarity between the capability and disposition concepts (acting as actualizing properties of an agent and actualizable properties of an object, respectively), we can extend this pattern to model objects and their dispositions. By defining symmetric axioms over object parts (e.g., \texttt{GraspableDisposition $\equiv$ hasPart some Handle})  and a dedicated disposition instance, the DL reasoner can infer these dispositions, as illustrated in Figure~\ref{fig:capa_disp_ontology} (right), where a mug exhibits a containing disposition via its body and a graspable disposition via its handle.

\paragraph{Functional Affordances}
Because affordance relations emerge from complementary capabilities and dispositions, their inference relies on identifying compatible agent and object instances. To achieve this, two reasoning strategies can be deployed: (i) defining SWRL rules that match required capabilities and dispositions in their antecedents to assert direct affordance relations in their consequents, or (ii) utilizing a custom reasoning engine to dynamically evaluate instance compatibility and assert the affordance relation from the agent to the object.

\begin{figure}[h]
    \centering
    \includegraphics[width=\columnwidth]{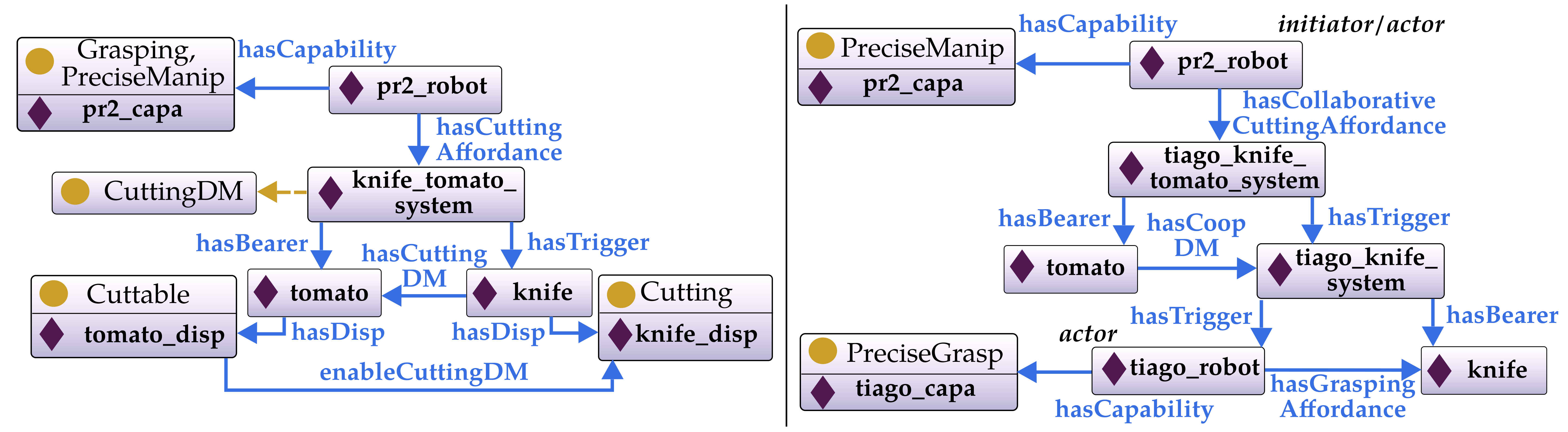}
    \caption{Ontology patterns to infer a cutting affordance toward a dispositional match between a tomato and a knife (left), and a collaborative cutting affordance through cooperation with another robot (right).}
    \label{fig:ontolog_dm}
\end{figure}

While SWRL rules suffice for single agent-object affordances, our framework also models reciprocal object-to-object dispositions, such as the interaction between a knife (bearing a \texttt{CuttingDisposition}) and a tomato (bearing a \texttt{CuttableDisposition}). Modeling such interactions requires instantiating a reified system entity (e.g., \texttt{knife\_tomato\_system}) to represent the dual-object coupling. However, standard DL reasoners and SWRL implementations cannot dynamically create new individual instances. This limitation justifies our custom reasoning engine, which instantiates the composite interaction system, links it to its bearer and target objects based on their reciprocal dispositions, and asserts the affordance relation from the acting agent toward the reified system. Figure~\ref{fig:ontolog_dm} (left) illustrates it, where the \texttt{pr2\_robot} acquires a cutting affordance toward the system via its grasping and precise manipulation capabilities.

\paragraph{Cooperative Affordances}
Beyond single-agent affordances, the presence of multiple agents within a shared environment can yield novel action possibilities through cooperative behavior. When complementary capabilities across agents are combined and communication is possible, goal-directed social affordances can emerge (\textit{cooperative affordances}). We formalize four multi-agent interaction patterns that extend our dispositional matching paradigm by positioning an acting agent (\textit{actor}) as the \textit{trigger} (holding an actualizing disposition), while partner agents or environmental entities serve as \textit{bearers} (possessing actualizable dispositions). Through communication, an \textit{initiator} agent can infer a cooperative affordance toward these systems via:
\begin{enumerate}
    \item \textbf{Exploitation:} Leverage a secondary agent to actualize a disposition on a target object or a pair of compatible objects;
    \item \textbf{Collaboration:} Execute complementary actions where two agents simultaneously actualize distinct yet compatible dispositions toward a shared goal;
    \item \textbf{Coordination:} Orchestrate two partner agents, each possessing required sub-capabilities, to execute a complementary dispositional actualization;
    \item \textbf{Transitive Action:} Act transitively through an intermediary agent to trigger a dispositional actualization chain toward a distant target.
\end{enumerate}

Accordingly, the resulting cooperative affordance relation links the initiating agent (\textit{initiator}) to a reified system instance that encapsulates the composite group of cooperating agents and target environmental entities. For instance, a \texttt{pr2\_robot} possessing a precise manipulation capability (but lacking a precise grasping capability) can leverage a \texttt{tiago\_robot} that holds the latter to jointly cut a tomato. As shown in Figure~\ref{fig:ontolog_dm} (right), the \texttt{tiago\_robot} is inferred as having a grasping affordance toward the knife from its grasping capability. Together, these two entities form a reified system that remains compatible with the tomato, as it retains the knife's actualizing disposition (reciprocal to the tomato's actualizable disposition). This compatibility yields a second reified system embedding both the tomato and the \texttt{tiago\_knife\_system}. Finally, because the \texttt{pr2\_robot} holds the required manipulation capability to actualize the tomato's disposition, it is inferred as having a collaborative cutting affordance toward this composite system.

\subsection{Open Challenges}

While our affordance reasoning framework effectively derives embodiment-aware action possibilities, several key challenges remain for achieving a fully automated affordance knowledge graph:

\paragraph{I. Parameterized Capability Representation}
Anchoring capabilities to a single abstract entity ensures graph compactness but limits quantitative expressiveness. Indeed, incorporating numerical parameters, such as maximum jaw opening width or peak continuous force, requires extending capabilities with concrete data properties (e.g., \texttt{hasMaxOpeningWidth} with \texttt{xsd:float} values) and dedicated individual instances (e.g., \texttt{grasping\_capa}). This finer-grained representation would enable downstream motion planners and low-level controllers to directly query kinematically grounded affordance limits.

\paragraph{II. Bidirectional Task-Planning Integration}
Generating an affordance representation across multiple robots and objects produces a dense knowledge graph that must be tightly coupled with downstream symbolic modules to benefit the broader robotic architecture. For instance, a task planner can query the inferred agent-specific affordances to automatically initialize its planning domain with grounded preconditions and an informed decision space. Conversely, this coupling must operate bidirectionally: executing a selected action alters the state of the environment, requiring post-conditions from the planning domain to propagate back into the ontology so that newly emerging affordances can be dynamically re-inferred.

\paragraph{III. Dynamic Individual Instantiation}
Standard DL reasoners and monotonic SWRL semantics cannot dynamically generate new individuals during rule firing. While systems like KnowRob~\cite{beetz2018know} bypass this using Prolog, our framework uses a lightweight procedural layer: upon detecting capability or disposition updates, the custom reasoner instantiates reified system entities and asserts them back into the knowledge graph. However, this introduces scalability trade-offs, as the recursive nesting of multi-agent cooperative systems can lead to combinatorial explosion and an increasingly dense knowledge graph, necessitating strict cardinality constraints.\\

\noindent Overall, this formal affordance reasoning framework enables the construction of a knowledge graph representing action possibilities grounded in robot embodiment (Section~\ref{sec:grounding}) through capabilities. Through automated inference, the representation dynamically updates affordance relations as bodily/environmental changes occur, maintaining an up-to-date semantic abstraction. While it deterministically infers logically valid action possibilities, it does not yet yield a fully actionable representation, as symbolic task-planning variables (e.g., preconditions and effects) remain the domain of dedicated planning modules. Similarly, motion-planning parameters are omitted, as continuous kinematic procedures operate outside pure semantic abstraction. Nevertheless, the framework enhances system transparency by deriving every affordance relation entirely from semantic definitions, generating formal logical proofs that feed directly into our explainability pipeline (Section~\ref{sec:explainability}).

\section{Explainability: Verbalizing Inferred Affordances}
\label{sec:explainability}

Deriving affordance knowledge graphs via DL reasoning provides transparent, explainable foundations for every inferred action possibility. In contrast to opaque end-to-end neural frameworks, each inferred assertion is supported by a \textit{justification}, defined as the minimal set of explicit facts required to deduce that statement. These logical proofs can be explored within the knowledge graph to understand why a robot is enabled with a specific action\footnote{This affordance framework targets the semantic explanation of \textit{why} a given action possibility is enabled, rather than addressing task-level action selection (\textit{which}) or the motion-level execution of \textit{how} the action is physically performed.}. However, while raw OWL-formatted justifications are semantically transparent to knowledge engineering experts, robot explanations must also be accessible to non-expert human operators—for instance, enabling a robot during human-robot interaction to answer queries such as \textit{``Why do you have a grasping affordance toward the mug?''} via natural language display or Text-to-Speech synthesis.

Verbalizing ontologies into human-readable text has been an active area of research for decades. Early efforts focused on Controlled Natural Languages (CNLs), which map formal DL constructs to constrained syntactic templates. However, CNL-generated explanations suffer from rigid phrasing, repetitive syntax, and poor conversational naturalness. With the rapid advancement of LLMs in natural language generation and ontology understanding, the robotics community has increasingly leveraged these models to enhance explainability, ranging from task-plan preferences~\cite{olivares2026blending} to decision-making in question-answering systems~\cite{schiese2025towards}. While LLMs have demonstrated strong capabilities in translating ontological axioms into fluent text, existing benchmarks primarily evaluate isolated, class-level assertions~\cite{hao2024analyzing}. Recent hybrid approaches instead use LLMs to summarize CNL-generated text to improve fluency~\cite{zaitoun2024generating}, where models merely prune redundancies from intermediate CNL paragraphs rather than directly translating raw, structured OWL assertions.

In contrast, we investigate whether LLMs can effectively perform end-to-end verbalization of complex, multi-fact affordance justifications directly from raw OWL traces. Through an empirical evaluation, we analyze how structural complexity and prompt design, including axiom complexity, ordering, and rule inclusion, influence translation fidelity, assessing whether off-the-shelf LLMs can be reliably integrated into a neurosymbolic framework to provide transparent, human-understandable explanations.

\subsection{Contribution Summary}

To evaluate the performance of LLMs in verbalizing ontology justifications, we constructed an affordance-focused dataset derived from Semantic Web Rule Language (SWRL) inferences. Each SWRL rule asserts a specific affordance relation between an agent and an object as its consequent (e.g., \texttt{canGrasp}). The antecedents comprise facts specifying agent capabilities, object dispositions (similarly to our formal affordance reasoning model), contextual relational constraints (e.g., \texttt{isOnTopOf}), and numerical parameters (e.g., gripper opening width). Building upon the affordance framework detailed in Section~\ref{sec:reasoning}, capabilities and dispositions map to class expressions through constituent parts and state properties (e.g., \texttt{isEmpty value "true"\^{}\^{}xsd:boolean}).

\paragraph{Experimental Methodology}
To analyze sensitivity to structural complexity and prompt formatting, we evaluated verbalization across three complexity levels defined by justification trace length (number of supporting facts). We also introduced semantic concept variations across interchangeable objects and components (e.g., swapping a mug handle for a shovel shaft in \texttt{canGrasp} contexts). Furthermore, we benchmarked performance under three prompt conditions: (i) \textit{baseline}, with justification facts presented in standard logical derivation order; (ii) \textit{shuffle}, with justification facts randomly permuted; and (iii) \textit{rule}, with the explicit SWRL inference rule provided alongside the justification trace.

Translation quality was evaluated using two human-annotated metrics: \textit{Correctness} (verifying that generated statements are logically sound and faithful to the input facts without hallucinating unbacked assertions) and \textit{Completeness} (measuring the proportion of input justification facts conveyed in the explanation).

\paragraph{Key Empirical Findings}
Our evaluations revealed three primary insights regarding LLM behavior:
\begin{itemize}
    \item \textbf{Complexity Impairs Completeness:} Increased justification complexity (longer derivation chains) led to a significant decrease in completeness, with models failing to incorporate all supporting facts.
    \item \textbf{Sensitivity to Fact Ordering:} Shuffling justification facts reduced both correctness and completeness, demonstrating that LLMs rely heavily on sequential pattern matching rather than abstract logical structure when translating formal traces.
    \item \textbf{Rule Context Enhances Correctness:} Providing the SWRL rule in the prompt significantly increased correctness without degrading completeness, as the explicit rule structure helps the model bind concepts accurately and prevents hallucinated relational claims.
\end{itemize}

\subsection{Open Challenges}

While our empirical evaluations demonstrate that LLMs are promising tools for verbalizing ontology-based justifications, several key challenges remain before achieving seamless framework integration.

\paragraph{I. Comprehensive DL Entailment Verbalization}
Our evaluation focused on rule-based SWRL inferences; however, a fully autonomous explainability module must verbalize all forms of ontological entailment. In DL knowledge graphs, inferences can stem from property chains, general concept inclusions (GCIs), and equivalence axioms. While our engineered SWRL rules implicitly embed many of these constructs, a complete neurosymbolic explainability engine requires isolated evaluations across each DL inference primitive (as well as instantiated reified systems) to ensure every entailed fact can be reliably translated into transparent natural language.

\paragraph{II. User Study for Explainability Assessment}
While our metrics evaluated the logical correctness and completeness of model outputs, true explainability depends on human-centered validation. To verify whether these verbalized justifications enhance transparency and trust for human operators, an empirical user study is required. Future work should evaluate how non-expert operators comprehend LLM-generated explanations compared to traditional CNL outputs or raw justification traces in real-world human-robot interaction scenarios.\\

\noindent Overall, integrating LLM-based justification verbalization bridges the gap between formal ontology and human-accessible transparency within our overall affordance framework. By pairing deterministic DL and SWRL reasoning with NL generation, the system transforms logical proofs into intuitive explanations without sacrificing traceability. Consequently, non-expert operators can directly query and understand why specific functional or cooperative affordances are enabled. It can foster trust and facilitate human-robot collaboration while preserving the semantic precision required for downstream robotic execution.

\section{Conclusion}

In this paper, we presented a neurosymbolic framework that bridges low-level robotic morphology with high-level semantic affordance reasoning and natural language explainability. By consolidating automated hardware abstraction, capability-grounded affordance modeling, multi-agent cooperative systems, and LLM-based justification verbalization into an integrated framework, we illustrated how these complementary modules build upon one another to ground, derive, and explain action possibilities. The resulting knowledge graph provides a semantic layer for downstream execution, informing symbolic planners for heterogeneous multi-robot task allocation while supplying low-level motion planners with affordance-constrained priors. Furthermore, we identified key open challenges currently limiting fully autonomous affordance reasoning and outlined future directions to address them. Ultimately, this framework establishes a grounded foundation for advancing autonomous robot deployment and human-robot collaboration. By leveraging embedded foundation models executed directly on-board, it unlocks commonsense reasoning for resource-constrained edge robotics while maintaining a verifiable semantic layer for safe decision-making.

\begin{acknowledgments}
This work was supported by the French National Research Agency (ANR) under project HumFleet (grant ANR-23-CE33-0003) and project ELSA (grant ANR-21-CE33-0019).

\end{acknowledgments}


\section*{Declaration on Generative AI}

During the preparation of this work, the authors used Google Gemini in order to perform grammar and spelling check, and fluency enhancement. After using this tool, the authors reviewed and edited the content as needed and take full responsibility for the publication’s content.

\bibliography{biblio}


\end{document}